%% file: main.tex
\documentclass{article}

\usepackage[dblblindworkshop,final]{neurips_2026}

\usepackage[utf8]{inputenc}
\usepackage[T1]{fontenc}
\usepackage{hyperref}
\hypersetup{hidelinks}
\usepackage{url}
\usepackage{booktabs}
\usepackage{amsfonts}
\usepackage{amsmath}
\usepackage{amssymb}
\usepackage{bm}
\usepackage{nicefrac}
\usepackage{microtype}
\usepackage{xcolor}
\usepackage{graphicx}
\usepackage{subcaption}
\usepackage{listings}
\usepackage{float}
\usepackage{placeins}
\usepackage[font=small]{caption}

\makeatletter
\if@anonymous
  \hypersetup{pdfauthor={}}
\fi
\makeatother

\title{Novelty and Correctness: Task-Aligned Uncertainty Estimation in Vision-Language Models}

\workshoptitle{Foundations of LLM Post-Training in Changing Environments (FLLMPT)}

\author{%
  Kyoungwan Woo \\
  Themis AI, Inc. \\
  \texttt{andrew@themisai.io} \\
  \And
  Ege Demir \\
  Themis AI, Inc. \\
  \texttt{ege@themisai.io} \\
  \And
  Stewart Jamieson \\
  Themis AI, Inc. \\
  \texttt{stewart@themisai.io} \\
}

\begin{document}

\maketitle

\begin{abstract}
Task-specific finetuning of vision-language models (VLMs) can produce well-formed outputs even as deployment inputs drift and accuracy degrades. We study \emph{task-aligned uncertainty estimation}, which places estimators according to the task's failure modes. We evaluate a task-specific finetune of Qwen3.5-9B on 6,900 inputs across 23 controlled shift conditions: single and multi-property shifts in visual style and corruption, diagram structure, and labeling conventions. Decoder softmax distinguishes incorrect outputs well within individual conditions (0.89 AUROC) but is less sensitive to input shift (0.72 AUROC). Conversely, input shift is most detectable in intermediate vision encoder representations: distance and reconstruction-based estimators achieve 0.97-0.98 AUROC but weakly discriminate correctness (0.61-0.67 AUROC). At the token level, hidden-state probes substantially outperform softmax at identifying incorrect content tokens (0.96 vs. 0.65 AUROC; 0.73 vs. 0.18 AP). Softmax confidence instead drops sharply at error onset (0.92 AUROC) but recovers within a few tokens. These results indicate that, in constrained VLM tasks, input shift and prediction correctness are better estimated separately at different representation locations.
\end{abstract}

\section{Introduction}
\label{sec:intro}
A task-specific VLM may receive the same prompt on every request and return a fixed output schema, with only the image changing. As deployment inputs drift, the model can continue producing valid JSON even when its extracted content is wrong. Well-formed outputs therefore do not establish prediction correctness.

Uncertainty in generative models is commonly estimated from token probabilities, predictive entropy, semantic uncertainty, or decoder representations \citep{kuhn2023semantic,farquhar2024detecting,azaria2023internal,kossen2024sep,obeso2025realtime}. These signals describe the prediction but need not measure departure from the training distribution. Predictive uncertainty may reflect observation noise or limitations in the model \citep{kendall2017uncertainties}; evidential approaches distinguish a lack of supporting evidence, or \emph{vacuity}, that can increase on out-of-distribution inputs \citep{sensoy2018edl,hu2021multidim}. In open-ended generation, low confidence can also reflect multiple valid continuations rather than an incorrect prediction \citep{kuhn2023semantic,farquhar2024detecting}.

We study a constrained extraction task with a deterministic output target, which reduces ambiguity in softmax-based correctness estimation. We distinguish \textbf{input novelty}, the degree to which an input differs from the finetuning distribution, from \textbf{prediction correctness}, whether the generated output matches its reference. These quantities need not vary together: substantial distribution shift can leave task accuracy unchanged, while other shifts can cause significant prediction errors.

We consider two hypotheses for estimator placement. \textbf{Modality alignment} predicts that input novelty is most detectable in representations of the modality undergoing shift. \textbf{Label locality} predicts that correctness is most detectable near the units where errors occur, rather than only from an aggregated response. In this task, the hypotheses point to vision encoder representations for novelty and decoder output probabilities at content-token level for correctness.

We evaluate a task-specific finetune of Qwen3.5-9B \citep{bai2025qwen35vl} on 23 controlled shifts, covering visual style and corruption, diagram structure, and labeling conventions. Single-property conditions isolate individual changes, while one combined condition mixes them. Structure and convention shifts also change what must be extracted from the image. We measure input novelty and output correctness separately, compare distance and reconstruction-based estimators across vision encoder depth, and examine decoder softmax and hidden-state probes at response and token level.

\subsection{Contributions}

Prior work distinguishes distribution-shift detection from misclassification detection \citep{hendrycks2017baseline,kim2023unified,jaeger2023call}. We examine where each signal is recoverable within a finetuned VLM. Our contributions are:
\begin{enumerate}
    \item A controlled shift benchmark that separates input novelty from prediction correctness, with exact response and token-level labels.
    \item Two task-derived placement hypotheses, modality alignment for input novelty and label locality for prediction correctness.
    \item A comparison of encoder novelty estimators and decoder correctness scores across representation locations, with estimator selection on held-out development data.
\end{enumerate}

\section{Related Work}

\paragraph{Misclassification and distribution-shift detection.}
Maximum softmax probability is a standard baseline for detecting both incorrect predictions and out-of-distribution inputs \citep{hendrycks2017baseline}. Predictive uncertainty can degrade with distribution shift \citep{ovadia2019trust}; ImageNet-C provides graded corruption conditions for evaluating this behavior \citep{hendrycks2019benchmarking}. Broader comparisons show that shift detection and failure detection favor different estimators \citep{kim2023unified,jaeger2023call}. We study this distinction across representation locations in a generative VLM.

\paragraph{Decoder-side uncertainty and correctness estimation.}
Decoder uncertainty is commonly measured from token probabilities, entropy, or sequence likelihood. Semantic entropy groups generated responses by meaning \citep{kuhn2023semantic,farquhar2024detecting}, while Semantic Entropy Probes estimate it from hidden states \citep{kossen2024sep}. Hidden activations can also predict truthfulness, correctness, and hallucination \citep{azaria2023internal,burns2023discovering,marks2024geometry,chen2024inside,obeso2025realtime}, but representation-based detectors may generalize poorly under shift \citep{dubanowska2025generalize}. These methods target properties of the prediction rather than input novelty relative to the finetuning distribution.

\paragraph{Representation-space novelty detection.}
Input novelty can be estimated from distances to clean training representations or from reconstruction error. We use Mahalanobis distance \citep{lee2018mahalanobis}, nearest-neighbor distance \citep{sun2022knn}, and autoencoder reconstruction \citep{zhou2023rethinking} across vision encoder layers. This comparison measures how novelty detection changes with representation depth.

\paragraph{VLM failure prediction.}
VLM failure predictors use several representation locations. HALP probes visual and query representations before generation \citep{kogilathota2026halp}, and TruthPrInt identifies token-level directions associated with object hallucination \citep{duan2025truthprint}. HARMONY combines output probabilities and hidden representations \citep{mushtaq2025harmony}, while ViLU combines visual and textual features \citep{lafon2025vilu}. VL-Uncertainty estimates uncertainty from semantically equivalent image and text perturbations \citep{zhang2024vluncertainty}. These approaches focus on prediction failure or uncertainty. We also measure distribution shift of the input itself.

\section{Task, Benchmark, and Protocol}
\label{sec:task}

\subsection{Task and ground truth}

We evaluate Qwen3.5-9B \citep{bai2025qwen35vl} on a constrained visual extraction task. Given a call-flow sequence diagram and a fixed prompt, the model produces JSON containing the use-case name, participating processes, and each message step's description, source, destination, and direction. The prompt and output schema remain fixed, and each diagram has a single deterministic target. This supports exact correctness evaluation with little ambiguity from alternative valid outputs.

Images are rendered with a long side of up to 1620 pixels. Generation uses greedy decoding with \texttt{max\_new\_tokens = 1024}. We construct each target graph and reference JSON before rendering its image. A response is correct only if its canonicalized JSON matches the reference exactly. JSON validity measures syntactic validity. Token errors are identified by aligning generated tokens with the tokenized reference. Neither human annotators nor an LLM judge label the outputs.

\subsection{Controlled shift ladder}
\label{sec:shift-suite}

The finetuning distribution, \texttt{L0}, contains small call-flow graphs with 2-5 processes and 3-8 steps, using telecom process names and a single renderer, font, palette, and visual style. Images are clean and contain no decorations. We vary the generator along three axes (Table~\ref{tab:ladder}):
\begin{itemize}
    \item \textbf{Style}: alternate renderer styles (S1), different diagram engines (S2), varied fonts, palettes, and page layouts (S3), and six corruptions at weak or strong severity applied to S3 (S4). These changes preserve the target label.
    \item \textbf{Structure}: dense graphs with container headers (T1), self-messages and richer arrow semantics (T2), and long call flows with 20-35 steps (T3).
    \item \textbf{Convention}: multi-line and numbered descriptions (C1), nested box nodes (C2), database nodes (C3), and visual decorations that must be ignored (C4).
\end{itemize}
Each single-property condition changes one generator property relative to its reference distribution. S4 applies one image corruption to S3 rather than directly to \texttt{L0}. A final \textbf{kitchen-sink} condition combines changes across axes. Structure and convention conditions can change both the diagram content and its correct label; they are not limited to visual corruption. Their visual and semantic effects are not independently isolated. Figure~\ref{fig:examples} shows example inputs.

Training, development, and test splits use disjoint random seeds. No figure is repeated, and no test reference output appears in training. Conditions contain independently generated diagrams rather than shared diagrams rendered under different shifts. Comparisons between corruption severities are therefore unpaired.

\begin{table}[t]
    \caption{Controlled shift ladder. Single-property conditions are defined relative to \texttt{L0}, except S4, which applies one corruption to S3, and the kitchen sink, which combines all shifts except S4 and T3. Each rung contains $n=300$ test figures.}
    \label{tab:ladder}
    \centering
    \small
    \resizebox{\linewidth}{!}{%
    \begin{tabular}{llll}
        \toprule
        Axis & Rung & What changes & Label changes? \\
        \midrule
        Base       & L0 & n/a (finetuning distribution) & n/a \\
        Style      & S1 & renderer sub-styles (activation bars, header grid) & no \\
                   & S2 & PlantUML, Mermaid, D2 engines & no \\
                   & S3 & fonts, palettes, monochrome, page compositing, scan raster & no \\
                   & S4$\times$12 & S3 $+$ blur / noise / low-res / JPEG / contrast / skew, weak or strong & no \\
        Structure  & T1 & 6-8 processes, 12-16 steps, container headers & yes \\
                   & T2 & self-messages, bidirectional arrows, chains & yes \\
                   & T3 & 20-35 steps & yes \\
        Convention & C1 & multi-line / below-arrow text, numbered messages & yes \\
                   & C2 & nested box nodes (``Outer - Inner'') & yes \\
                   & C3 & database store nodes & yes \\
                   & C4 & call-outs, annotation boxes, markers to ignore & no \\
        Mixed      & kitchen sink & combined synthetic distribution (all of the above except S4 and T3) & yes \\
        \bottomrule
    \end{tabular}}
\end{table}

\begin{table}[t]
    \caption{S4 image-transform parameters applied to S3 images. Entries marked $^\dagger$ include an additional effect: a 7-9\,px directional smear for strong blur, a coarse-grain field for strong noise ($0.6\sigma_n$ at quarter resolution, bilinearly upsampled), and uneven toner fade for strong contrast.}
    \label{tab:corruption}
    \centering
    \small
    \begin{tabular}{lcc}
        \toprule
        Transform & Weak & Strong \\
        \midrule
        Blur (Gaussian)           & $\sigma=1.3$ & $\sigma=4.4^\dagger$ \\
        Noise (Gaussian)          & $\sigma_n=9$ & $\sigma_n=38^\dagger$ \\
        Low resolution            & $1.6\times$ & $3.3\times$ \\
        JPEG quality              & $q=45$ & $q=10$ \\
        Contrast fade             & $\alpha=0.62$ & $\alpha=0.26^\dagger$ \\
        Rotation + perspective    & $\pm1.8^\circ$, $0.6\%$ & $\pm9.0^\circ$, $3.4\%$ \\
        \bottomrule
    \end{tabular}
\end{table}

\subsection{Task-specific finetune}

We finetune Qwen3.5-9B on 4{,}700 \texttt{L0} examples, holding out 300 for validation. Rank-32 LoRA adapters \citep{hu2022lora} ($\alpha=64$, dropout $0.05$) are applied to the decoder SwiGLU MLP projections in all 32 layers. Attention projections, the vision encoder, and the vision-to-text merger remain frozen. We use AdamW with learning rate $10^{-4}$, effective batch size 16, 900 steps (about three epochs), and warmup ratio $0.03$. The model is finetuned only on the base distribution.

\FloatBarrier
\subsection{Evaluation protocol}
\label{sec:protocol}

\paragraph{Splits.}
Each condition has 300 test figures. We use separate development sets for encoder novelty estimation and decoder correctness probing. Encoder estimator locations and variants are selected using 100 examples from each of the 23 shifted conditions, with the 300 held-out \texttt{L0} validation figures as the clean reference. Decoder probes are fitted and selected on a 3{,}744-response development pool spanning 19 shifted conditions, constructed by random sampling within condition groups allocated using the base model's validation accuracy (90:10 well-handled to difficult; Appendix~\ref{app:probe-dev}). Novelty estimators are fitted on clean \texttt{L0} training data only; correctness probes require labeled shifted examples because clean training data contain too few errors. Thus the probes receive shift-specific correctness supervision, whereas novelty estimators use shifted development data only for selection.

\paragraph{Metrics.}
Novelty AUROC distinguishes inputs from each shifted condition against the 300 clean test figures and is macro-averaged across the 23 shifted conditions. Correctness AUROC distinguishes incorrect from correct predictions. We report correctness both within individual conditions, macro-averaged, and pooled across all test outputs. The within-condition metric removes the correlation between shift condition and error rate. Conditions with fewer than 5 correct or 5 incorrect outputs are excluded from this average, leaving 12 of 24 conditions (Appendix~\ref{app:evaluation}).

Token-level evaluation includes only \emph{content} tokens inside JSON string values, such as process names and message descriptions. Structural JSON tokens are almost always correct and would inflate AUROC by adding trivially correct negatives. We report both AUROC and average precision for token-level estimates. All intervals are 95\% bootstrap intervals over responses with 1{,}000 unpaired resamples. Response-level correctness scores are adjusted for generation length (Appendix~\ref{app:evaluation}).

\section{Task-Aligned Estimators}

\subsection{Decoder-side correctness}

\paragraph{Softmax confidence.}
For each generated token, we record the maximum softmax probability and predictive entropy. Our response-level correctness score is $1-$ mean confidence, and the token-level score is $1-$ token confidence. Appendix~\ref{app:softmax} compares other response aggregations.

\paragraph{Hidden-state probes.}
Following \citet{azaria2023internal} and \citet{kossen2024sep}, we fit L2-regularized logistic probes at all 64 decoder block inputs, covering the attention and MLP inputs of 32 layers. A response-level probe predicts whether the full output is incorrect from its mean hidden state. A token-level probe predicts whether an individual content token is mismatched. For each generated token, the probe uses the hidden state at that token position, after the token has entered the decoder, whereas softmax confidence comes from the preceding position used to predict the token. Thus the probe is a post-generation mismatch detector and softmax a pre-generation confidence score, so their token-level results do not assume identical information access. Probes are trained on labeled development data, with layer selection by cross-validation before test evaluation.

\subsection{Encoder-side novelty}

\paragraph{Reconstruction.}
We fit undercomplete autoencoders to clean training activations at each representation location. Each patch is reconstructed independently, and mean reconstruction error across patches gives the image-level novelty score (Appendix~\ref{app:novelty}).

\paragraph{Nearest-neighbor and Mahalanobis distance.}
At each representation location, we measure distance to the $k$-th nearest clean training embedding \citep{sun2022knn} and Mahalanobis distance from the clean training distribution \citep{lee2018mahalanobis}. Patch-level scores are averaged over patches. For image-level scores, we first mean-pool patch embeddings into one image vector. Each ViT layer has its own clean reference distribution, including a separately fitted mean and covariance for image-level Mahalanobis. We select patch or image-level variants on development data.

\paragraph{Locations.}
We fit the novelty estimators independently at every ViT block and the patch merger. We also fit reconstruction estimators on decoder block inputs to compare novelty along the vision-to-text pathway.

\section{Results}
\label{sec:results}

\begin{table}[t]
    \caption{
    Task performance and uncertainty estimation on the shift ladder (6{,}900 shifted and 300 clean test figures).
    Correctness AUROC is reported within-condition (macro over the 12 rungs with at least 5 errors and 5 correct outputs) and pooled over all 7{,}200 test outputs, and is length-adjusted for the decoder scores; novelty AUROC is macro-averaged over the 23 shifted rungs against the clean reference.
    Every block and layer was chosen on the development set; 95\% intervals are in Appendix~\ref{app:evaluation}.
    }
    \label{tab:main-results}
    \centering
    \small
    \begin{tabular}{lrrr}
\toprule
\multicolumn{4}{c}{\textbf{(a) Task performance}} \\
\midrule
Evaluation set & \multicolumn{2}{r}{Exact match} & JSON validity \\
\midrule
Clean reference (\texttt{L0}) & \multicolumn{2}{r}{1.000} & 1.000 \\
Style rungs (S1-S4) & \multicolumn{2}{r}{0.871}&1.000 \\
Structure rungs (T) & \multicolumn{2}{r}{0.644}&1.000 \\
Convention rungs (C) & \multicolumn{2}{r}{0.287}&1.000 \\
Kitchen sink & \multicolumn{2}{r}{0.137}&1.000 \\
\midrule
\multicolumn{4}{c}{\textbf{(b) Estimator-target alignment}} \\
\midrule
Estimator & Correct.\ (within-condition) & Correct.\ (pooled) & Novelty \\
\midrule
Decoder softmax ($1-$ mean confidence) & \textbf{0.892} & 0.943 & 0.719 \\
Decoder hidden-state probe (L18 attn) & 0.852 & \textbf{0.962} & 0.630 \\
Decoder autoencoder (L18 attn) & 0.781 & 0.918 & 0.779 \\
ViT autoencoder, block 11 & 0.652 & 0.441 & 0.969 \\
ViT $k$-NN (patch), block 11 & 0.671 & 0.513 & 0.962 \\
ViT Mahalanobis (image), block 16 & 0.614 & 0.426 & \textbf{0.984} \\
\bottomrule
\end{tabular}
\end{table}

\subsection{JSON remains valid even where most outputs are incorrect}
\label{sec:results-schema}

Exact-match accuracy falls from $1.000$ on clean inputs to $0.871$ on style shifts, $0.644$ on structure shifts, $0.287$ on labeling convention shifts, and $0.137$ on the combined shift (Table~\ref{tab:main-results}(a)). JSON validity remains $1.000$ in every condition.

\begin{figure}[t]
    \centering
    \includegraphics[width=\linewidth]{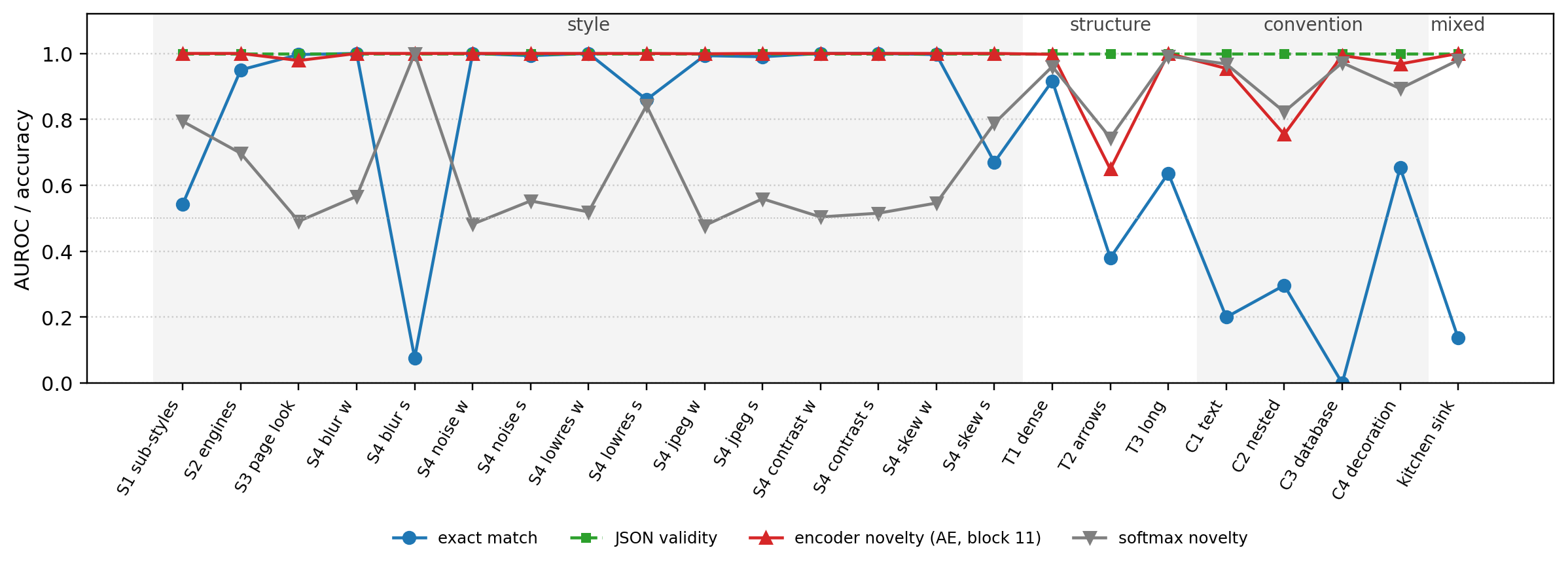}
    \caption{
    Exact-match accuracy, JSON validity, and novelty AUROC by shift condition.
    Encoder novelty (ViT autoencoder, block 11) remains high even when accuracy is unchanged; softmax-based novelty is strongest where accuracy falls. JSON validity is $1.000$ in every condition.
    }
    \label{fig:rungs}
\end{figure}

Accuracy is lowest for database nodes (C3, $0.000$), strong blur ($0.077$), multi-line descriptions (C1, $0.200$), nested boxes (C2, $0.297$), and arrow semantics (T2, $0.380$). By contrast, eleven of the fifteen style conditions retain accuracy of at least $0.95$ (Figure~\ref{fig:rungs}).

\subsection{Correctness and novelty favor different representation locations}
\label{sec:results-dissociation}

Decoder softmax distinguishes incorrect outputs well within individual conditions ($0.892$ AUROC), outperforming the hidden-state probe ($0.852$) and decoder autoencoder ($0.781$). It is less sensitive to input shift ($0.719$). Conversely, vision encoder estimators achieve $0.962$-$0.984$ novelty AUROC but weakly discriminate correctness within conditions ($0.614$-$0.671$; Table~\ref{tab:main-results}(b)).

\paragraph{Pooled versus within-condition correctness.}
Pooling all test outputs retains the association between shift condition and error rate that within-condition averaging removes. The decoder probe then outperforms softmax ($0.962$ versus $0.943$ AUROC), while encoder correctness scores fall to $0.426$-$0.513$. Style shifts can produce large encoder distances even when predictions remain correct, while structure and convention shifts can cause more errors with smaller representation changes. Encoder novelty therefore does not reliably rank individual prediction failures.

\paragraph{Softmax against hidden-state probes.}
The hidden-state probe is trained on labeled shifted development examples drawn from 19 conditions, with a deliberately imbalanced condition mixture (Appendix~\ref{app:probe-dev}). We measure sensitivity to this supervision by withholding one eligible condition at a time from probe training and evaluating on that condition (Table~\ref{tab:loro}). Mean probe AUROC falls from $0.911$ when the condition is included to $0.861$ when it is excluded; softmax reaches $0.897$ on the same examples. These results suggest that probe correctness discrimination depends on exposure to the evaluated shift; however, the eight eligible conditions have unequal sample sizes and the strong-noise row contains only five errors.

\paragraph{Combining the two.}
A logistic combination of softmax and encoder novelty reaches $0.863$ within-condition and $0.924$ pooled AUROC, below softmax alone. This combination is fitted with cross-validation on labeled test folds because clean training data contain no errors. We treat it as an exploratory comparison, not an independently held-out estimator (Appendix~\ref{app:evaluation}).

\subsection{Visual, structural and convention shifts}
\label{sec:results-axes}

Encoder novelty detects more than low-level image corruption. Image-level Mahalanobis reaches $0.999$ AUROC on style shifts, $0.947$ on structure shifts, and $0.948$ on labeling convention shifts; the autoencoder reaches $0.998$, $0.882$, and $0.918$. Detection remains strong for database nodes (C3), long call flows (T3), dense graphs (T1), and multi-line descriptions (C1). It is weaker for arrow semantics (T2, $0.649$-$0.858$ across estimators) and nested boxes (C2, $0.754$-$0.826$), where relatively small visual differences can change the target substantially.

Softmax responds most strongly to shifts that cause the largest drops in model accuracy. Its novelty AUROC reaches $1.000$ under strong blur, $0.842$ under strong downsampling, and $0.788$ under strong skew, but remains near chance ($0.48$-$0.57$) on style conditions where accuracy is largely unchanged.

S4 corruptions are applied on top of S3 page styling, which already yields high encoder novelty ($0.979$ for the autoencoder). Both severity levels of every corruption therefore reach at least $0.999$ novelty AUROC, leaving little room to distinguish severity. Accuracy still differs sharply between weak and strong blur ($1.000 \rightarrow 0.077$) and skew ($0.997 \rightarrow 0.670$).

\subsection{Novelty peaks in intermediate vision representations}
\label{sec:results-depth}

\begin{figure}[t]
    \centering
    \includegraphics[width=\linewidth]{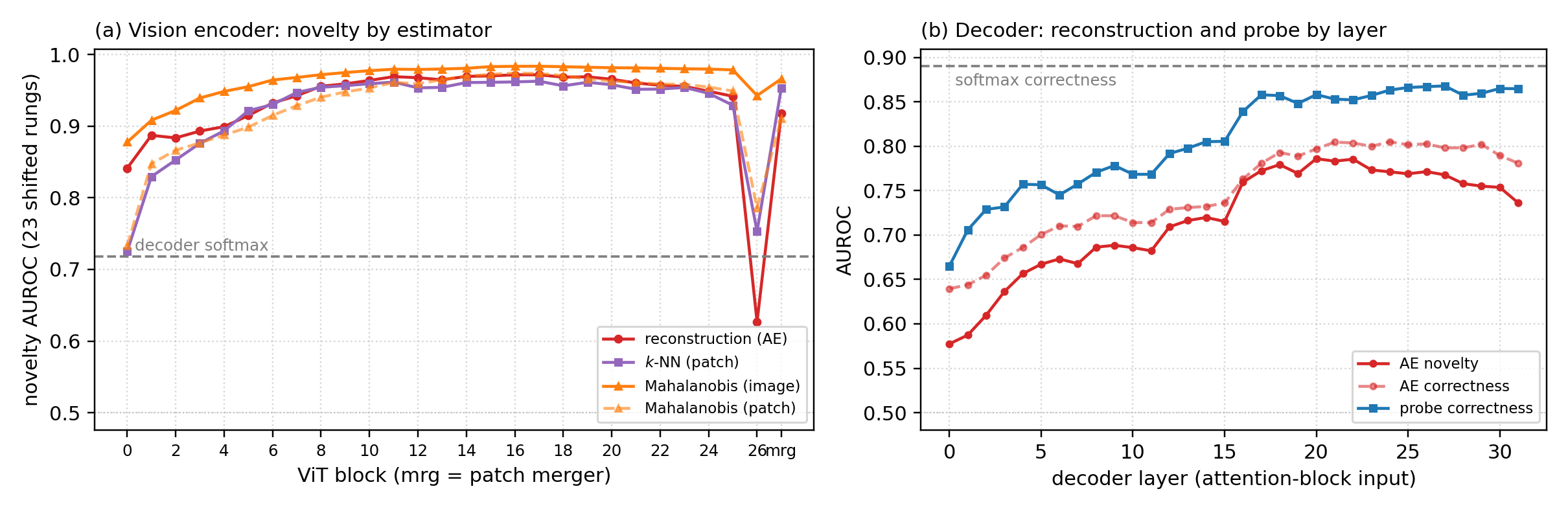}
    \caption{
    (a) Novelty AUROC across ViT blocks and the patch merger for reconstruction, $k$-NN, and Mahalanobis estimators, with softmax for comparison. Novelty is highest at intermediate depths; the final-block drop is stronger for patch-level scores than for image-level Mahalanobis.
    (b) Decoder reconstruction novelty and correctness, and hidden-state probe correctness across decoder layers, compared with softmax correctness.
    }
    \label{fig:depth}
\end{figure}

Input shift is most detectable in intermediate vision encoder representations. Across 27 ViT blocks, novelty AUROC increases through early layers and remains high across blocks 8-24 (autoencoder $0.949$-$0.972$, patch $k$-NN $0.946$-$0.963$, image-level Mahalanobis $0.972$-$0.984$; Figure~\ref{fig:depth}(a)). The same broad depth profile appears under reconstruction and distance-based scores.

At the final ViT block, novelty drops to $0.627$ for the autoencoder, $0.753$ for patch $k$-NN, and $0.786$ for patch Mahalanobis, then recovers at the patch merger. Image-level Mahalanobis changes less, reaching $0.943$ at the final block. The sharper drop in patch scores suggests that late-layer changes affect patch statistics more than the pooled image representation, although these results do not establish why.

The development set selects block 11 for the autoencoder and $k$-NN, and block 16 for image-level Mahalanobis. The strongest test blocks (16-17) differ from those selections by no more than $0.003$ AUROC.

\subsection{Decoder-side representations}
\label{sec:results-decoder}

Decoder reconstruction reaches at most $0.786$ novelty AUROC, at layer 20, compared with $0.962$-$0.984$ for the selected vision encoder estimators (Figure~\ref{fig:depth}(b)). At the selected layer 18, decoder reconstruction reaches $0.781$ within-condition correctness AUROC and the hidden-state probe reaches $0.852$, both below softmax ($0.892$). Novelty is less detectable in decoder representations, while softmax provides the strongest response-level correctness signal within conditions.
\subsection{Token-level correctness estimation}
\label{sec:results-onset}

We restrict token-level analysis to content tokens (Section~\ref{sec:protocol}): 519{,}496 tokens, of which 19{,}623 are mismatched. The onset analysis covers 1{,}539 localizable errors, each located at its first incorrect content token. A response can contribute zero or more onsets: multiple errors have separate offsets, while omissions have none (Table~\ref{tab:rungs}).

\begin{table}[t]
    \caption{
    Content-token AUROC and average precision on the test ladder, with 95\% intervals (bootstrap over responses).
    Negatives are correct content tokens; structural tokens are excluded.
    The token probe is fitted on the development pool described in Appendix~\ref{app:evaluation}.
    }
    \label{tab:onset}
    \centering
    \small
    \resizebox{\linewidth}{!}{\begin{tabular}{lccc}
\toprule
Score / cut & Onset vs correct & All-error vs correct & Post-onset vs correct \\
\midrule
Softmax $1-$confidence (AUROC) & 0.915 [0.907, 0.923] & 0.654 [0.639, 0.671] & 0.632 [0.615, 0.645] \\
Softmax $1-$confidence (AP) & 0.146 [0.134, 0.162] & 0.177 [0.167, 0.188] & 0.140 [0.131, 0.149] \\
Token probe (L18 attn) (AUROC) & 0.957 [0.951, 0.963] & 0.963 [0.958, 0.967] & 0.963 [0.959, 0.967] \\
Token probe (L18 attn) (AP) & 0.246 [0.209, 0.291] & 0.731 [0.703, 0.754] & 0.724 [0.691, 0.753] \\
Positive prevalence & 0.0031 & 0.0378 & 0.0349 \\
\bottomrule
\end{tabular}}
\end{table}

Hidden-state probes substantially outperform softmax at identifying incorrect content tokens (Table~\ref{tab:onset}). Across all erroneous tokens, the probe achieves 0.963 AUROC and 0.731 average precision (AP), compared with 0.654 AUROC and 0.177 AP for softmax. The difference persists after error onset, where the probe achieves 0.963 AUROC and 0.724 AP, compared with 0.632 AUROC and 0.140 AP for softmax.

\begin{figure}[t]
    \centering
    \includegraphics[width=0.5\linewidth]{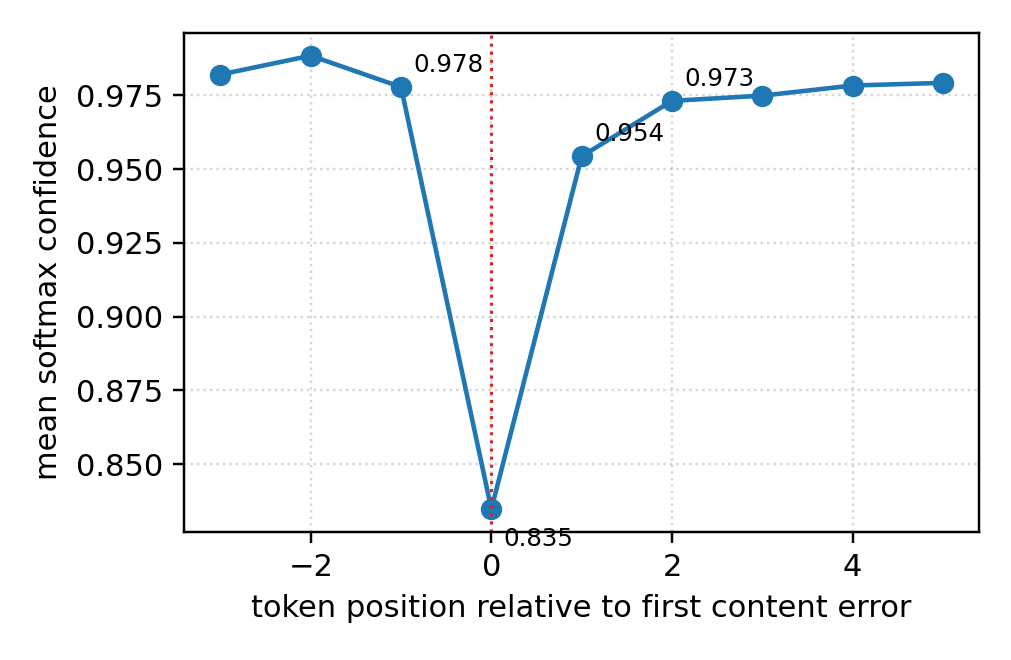}
    \caption{
    Mean softmax confidence around 1{,}539 localizable test error onsets.
    Confidence drops at onset and recovers within two tokens.
    }
    \label{fig:onset}
\end{figure}

Softmax confidence is most informative at error onset. Mean confidence falls from 0.978 one token before the error to 0.835 at onset, then recovers to 0.954 one token later and above 0.97 from two tokens onward (Figure~\ref{fig:onset}). Softmax distinguishes error-onset tokens from correct content tokens at 0.915 AUROC, but its discrimination weakens over the subsequent erroneous span. The hidden-state probe achieves 0.957 AUROC at onset and remains strongly discriminative throughout the span.

The probe's advantage is particularly large after error onset, when softmax confidence has largely recovered despite continued token mismatches. Its performance nevertheless benefits from supervision on labelled development examples from the evaluated shift conditions. Softmax's onset discrimination also comes with modest average precision (AP 0.146 at a positive prevalence of 0.3\%), limiting its usefulness for identifying individual errors. Excluding 1.3 million near-certain structural tokens avoids inflating AUROC with trivially correct predictions; including them raises softmax onset AUROC to 0.935 (AP 0.134). Per-rung onset results are in Appendix~\ref{app:onset-shift}.

\section{Discussion and Limitations}
\label{sec:discussion}

\paragraph{Scope of softmax correctness.}
The fixed prompt, output schema, and deterministic target leave little ambiguity among valid responses. This favors softmax-based correctness estimation. Its minor advantage over response-level probes within conditions may not extend to open-ended generation, where multiple continuations can be correct. At token level, the hidden-state probe already outperforms softmax both at error onset and across subsequent erroneous tokens.

\paragraph{Representation location.}
Input shift is most detectable in intermediate vision encoder layers. The late drop and recovery are strongest in patch-level scores, while image-level Mahalanobis is more stable. The depth analysis identifies useful representation locations but does not explain the mechanism. Structure and labeling convention shifts are detectable as well, although they also change the visual input, so the experiment does not isolate semantic shift from visual shift.

\paragraph{Use at deployment.}
Encoder novelty remains high on shifts where accuracy is nearly unchanged. It therefore provides a signal for monitoring the input distribution, not a substitute for prediction correctness. Correctness estimates could instead support review or abstention for individual outputs. We do not evaluate these downstream policies.

\paragraph{Limitations.}
Our results are limited to one finetuned VLM, one constrained extraction task, and a synthetic shift suite within the same diagram domain and output schema. Correctness probes are trained on an intentionally imbalanced pool covering 19 of 23 shifted conditions, which gives them labeled examples of some evaluated shifts but limits assessment of unseen ones. The leave-one-condition-out analysis examines this dependence only for the eight eligible pool conditions. Exact-match scoring counts partially correct outputs as incorrect, and token-level onset analysis cannot detect missing content that produces no generated mismatch. The representation-depth results are observational.

\section{Conclusion}

In constrained VLM tasks, input shift and prediction correctness need not be recoverable from the same representation location. In our extraction task, decoder softmax distinguishes incorrect outputs well within conditions, while intermediate vision encoder representations detect input shift more strongly, including changes in diagram structure and labeling conventions. Softmax confidence drops at error onset but recovers over the following tokens, while a hidden-state probe tracks the subsequent errors. These results support estimating input novelty and prediction correctness separately according to the task's failure modes.

\newpage
{\small
\bibliographystyle{plainnat}
\bibliography{references_rev}
}

\FloatBarrier
\newpage
\appendix
\section{Generator and label audit}
\label{app:generator}

We generate each example by sampling a target graph before rendering its image. The sampler determines the number of processes and steps and condition-specific properties such as self-messages, bidirectional and chained arrows, numbering, nested boxes, and database nodes. Process names, step descriptions, and use-case names come from fixed vocabularies containing telecom network elements, signaling messages, and generic placeholders. Each diagram uses a telecom, generic, or mixed vocabulary.

Foundation models were used to construct the vocabularies, which were fixed before generation. They are not used to render diagrams or judge model outputs. We serialize the reference JSON from the sampled graph, then render the diagram using \texttt{custom\_svg}, PlantUML, Mermaid, or D2 according to the condition. Rendering may include page compositing, captions, body-text distractors, and scan-like rasterization. S4 images also receive one corruption transform.

A minimal output example is:

\begin{lstlisting}
{
  "usecase_name": "",
  "processes": ["MRFP", "MSC", "AMF", "S-CSCF"],
  "steps": [
    {"description": "Diameter AAR", "src": "S-CSCF",
     "dst": "MRFP", "bidirectional": false},
    {"description": "Location Update Request", "src": "MRFP",
     "dst": "AMF", "bidirectional": false}
  ]
}
\end{lstlisting}

\begin{figure}[H]
    \centering
    \includegraphics[width=\linewidth]{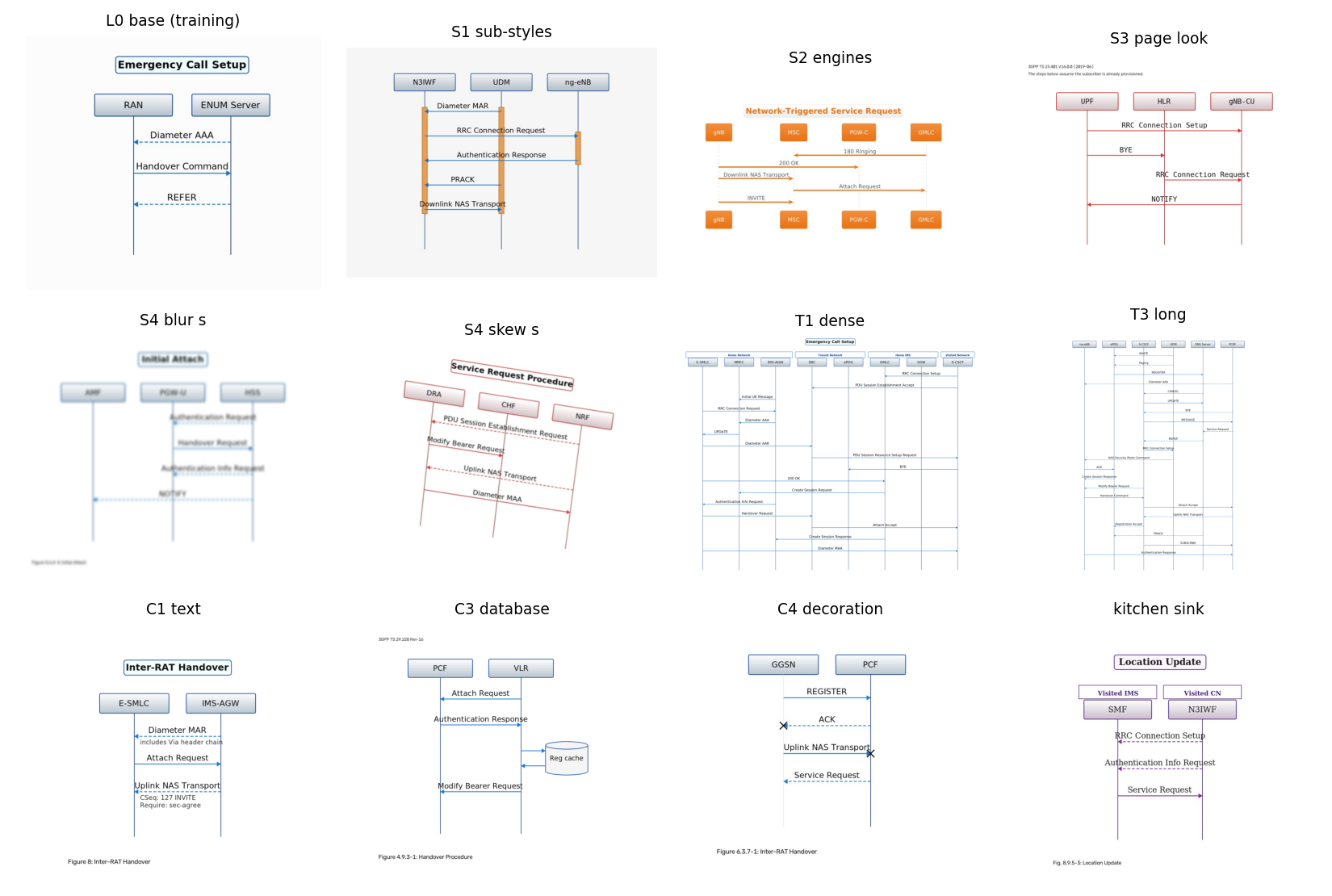}
    \caption{Test examples from twelve shift conditions. The top-left image shows the finetuning distribution; the others illustrate shifts in rendering, diagram structure, and labeling conventions.}
    \label{fig:examples}
\end{figure}

The label audit checks that every non-empty output label is represented by visible text or a symbol in the rendered image. Figure~\ref{fig:examples} shows examples from selected conditions.

The base dataset contains 5{,}000 \texttt{L0} figures: 4{,}700 for finetuning and 300 for validation. Each shifted condition includes 300 test figures, separate from the development figures. Encoder novelty selection uses 100 development figures per shifted condition; decoder probe development uses the stratified pool described in Appendix~\ref{app:probe-dev}. No test figure is included in the development pools. The finetuned model reaches $1.000$ exact match on clean \texttt{custom\_svg} test figures.

\section{Compute resources}
\label{app:compute}
All experiments ran on one RTX Pro 6000 Blackwell GPU with 96\,GB of memory. Finetuning took approximately 5 GPU-hours. Development generation and decoder activation caching took 4.5 GPU-hours; clean activation caching, estimator fitting, probe training, and ViT feature extraction took another 3.5 GPU-hours. Test generation with decoder estimators applied online took approximately 10 GPU-hours. The reported experiments used about 23 GPU-hours. Including an earlier synthetic-suite version and preliminary runs, total project compute was approximately 175 GPU-hours.

\section{Evaluation details}
\label{app:evaluation}

Within-condition correctness AUROC is macro-averaged across conditions with at least 5 correct and 5 incorrect outputs. Pooled correctness AUROC ranks all 7{,}200 test outputs together. Novelty AUROC compares each of the 23 shifted conditions with the same 300 clean test figures (Table~\ref{tab:rungs}). We report 95\% intervals from 1{,}000 unpaired bootstrap resamples over responses. These intervals capture sampling variability, not variation across training runs.

We adjust response-level correctness scores for generation length by fitting $\hat{s}(L)=\alpha+\beta L$ on the 300 held-out clean validation responses and using the residual $s-\hat{s}(L)$. Each score has its own fitted parameters. For softmax, adjustment changes AUROC from $0.890$ to $0.892$ within conditions and from $0.944$ to $0.943$ pooled. A length-only score reaches $0.671$ within conditions and $0.635$ pooled.

\paragraph{Combined estimator.}
The finetuned model makes no errors on clean training inputs, so there are no correctness labels with which to fit a supervised combination on that split. We instead combine standardized length-adjusted softmax and image-level Mahalanobis novelty from block 16 using class-balanced logistic regression with 5-fold cross-validation over test outputs. Mean standardized weights are $8.77$ for softmax and $-0.59$ for novelty. The combination reaches $0.863$ within-condition and $0.924$ pooled AUROC (Table~\ref{tab:ci}), below softmax alone. Because the logistic model uses labeled test folds, this is an exploratory comparison rather than an independently held-out deployment result.

\begin{table}[H]
    \caption{95\% bootstrap intervals for Table~\ref{tab:main-results}(b) (1{,}000 resamples, unpaired, within rung).}
    \label{tab:ci}
    \centering
    \small
    \resizebox{\linewidth}{!}{\begin{tabular}{lccc}
\toprule
Estimator & Correct.\ (within-condition) & Correct.\ (pooled) & Novelty \\
\midrule
Decoder softmax ($1-$ mean confidence) & [0.880, 0.910] & [0.937, 0.948] & [0.697, 0.740] \\
Decoder hidden-state probe (L18 attn) & [0.835, 0.875] & [0.957, 0.966] & [0.611, 0.648] \\
Decoder autoencoder (L18 attn) & [0.761, 0.812] & [0.912, 0.924] & [0.760, 0.798] \\
ViT autoencoder, block 11 & [0.625, 0.692] & [0.431, 0.451] & [0.966, 0.973] \\
ViT $k$-NN (patch), block 11 & [0.648, 0.711] & [0.502, 0.524] & [0.957, 0.966] \\
ViT Mahalanobis (image), block 16 & [0.583, 0.654] & [0.415, 0.436] & [0.981, 0.986] \\
Softmax $+$ ViT Mahalanobis (logistic, 5-fold CV) & [0.838, 0.885] & [0.916, 0.932] & n/a \\
\bottomrule
\end{tabular}}
\end{table}

\paragraph{Probe development pool.}\label{app:probe-dev}
The decoder-probe development pool contains 3{,}744 responses from 19 shifted conditions, with 240 incorrect outputs. It was originally constructed for active-learning experiments and reused for probe fitting, layer selection, and leave-one-rung-out analysis. The base model's per-condition \emph{validation} accuracy determined which conditions entered the pool and their sampling allocations, not which individual examples were selected. Ten well-handled conditions (at least 95\% validation accuracy) contribute 337 randomly sampled examples each, while nine difficult conditions (below 75\% validation accuracy) contribute 41--43 randomly sampled examples each. The two groups comprise approximately 90\% and 10\% of the pool, respectively; four other shifted conditions are not represented in probe development. The combined shift was excluded from pool construction. Within each selected condition, examples were sampled randomly without conditioning on correctness or uncertainty scores. Of 240 errors, 233 occur in difficult conditions and seven in well-handled conditions. The strong-noise condition accounts for five of those seven. Thus the pool is deliberately imbalanced across conditions and labels, but individual example selection was random. Encoder novelty estimator selection instead uses a separate set of 100 development examples per shifted condition.

\paragraph{Probe training.}
We fit the probes on standardized decoder block-input states with fixed L2 regularization (weight decay $10^{-3}$) and class-balanced loss. Response-level probes use hidden states averaged over the generated response. Token-level probes use individual content-token states, with all mismatches and a random sample of correct tokens, totaling 200{,}000 training tokens. We select layers through 5-fold cross-validation grouped by response on the development pool. Both probes select the attention-block input at layer 18.

\paragraph{Leave-one-rung-out probe.}
We measure probe generalization to unseen shifts by excluding one condition at a time from development training and evaluating the probe on that condition. We retain conditions with at least 5 correct and 5 incorrect outputs (Table~\ref{tab:loro}). Eight pool conditions meet this eligibility criterion. Seven contribute 41--43 examples each, whereas strong noise contributes 337 because it belongs to the well-handled group; only five of its examples are incorrect. Estimates for individual conditions, especially strong noise, are therefore uncertain. We report the unweighted mean over eligible conditions. This analysis measures transfer between conditions represented in the constructed development pool, rather than to all 23 test shifts.

\begin{table}[H]
    \caption{Response-level correctness AUROC on the eight eligible development-pool rungs: probe trained with the rung (5-fold CV), probe trained without it, and softmax on the same rows. The strong-noise rung contributes 337 responses but only five errors; other eligible rungs contribute 41--43 responses each.}
    \label{tab:loro}
    \centering
    \small
    \begin{tabular}{lrrrrr}
\toprule
Pool rung & $n$ & $n$ wrong & Probe (rung seen) & Probe (rung held out) & Softmax \\
\midrule
C1\_text & 41 & 29 & 0.968 & 0.937 & 0.739 \\
C2\_nested & 42 & 29 & 1.000 & 0.979 & 1.000 \\
C4\_decoration & 41 & 12 & 0.977 & 0.773 & 0.943 \\
S1\_substyles & 41 & 17 & 1.000 & 0.946 & 1.000 \\
S4\_noise\_strong & 337 & 5 & 0.851 & 0.898 & 0.897 \\
S4\_skew\_strong & 42 & 14 & 0.732 & 0.699 & 0.781 \\
T2\_arrow\_semantics & 43 & 32 & 0.844 & 0.744 & 0.895 \\
T3\_long & 41 & 20 & 0.919 & 0.910 & 0.926 \\
\midrule
Mean & & & 0.911 & 0.861 & 0.897 \\
\bottomrule
\end{tabular}
\end{table}

\section{Softmax aggregation ablation}
\label{app:softmax}
We compare four response-level aggregations of token confidence and entropy without length adjustment (Table~\ref{tab:softmax-agg}). Their within-condition AUROC differs by at most $0.016$, with mean entropy marginally strongest. We use $1-$ mean confidence for the main analysis.

\begin{table}[H]
    \caption{Raw response-level softmax aggregations on the test ladder.}
    \label{tab:softmax-agg}
    \centering
    \small
    \begin{tabular}{lrr}
\toprule
Score & Within-condition & Pooled \\
\midrule
$1-$ mean confidence & 0.890 & 0.944 \\
Mean entropy & 0.894 & 0.945 \\
$1-$ minimum confidence & 0.878 & 0.938 \\
Maximum entropy & 0.881 & 0.938 \\
\bottomrule
\end{tabular}
\end{table}

\section{Novelty estimator details}
\label{app:novelty}

\paragraph{Autoencoder.}
At each representation location, we fit an undercomplete autoencoder with a 256-dimensional hidden layer (\texttt{Linear} $\rightarrow$ \texttt{GELU} $\rightarrow$ \texttt{Linear}). The training set contains frozen activations from clean figures, with 256 sampled patches per image. We use MSE loss, AdamW at learning rate $10^{-3}$, batches of 8{,}192 patches, gradient clipping at norm $1.0$, and up to 20 epochs with early stopping on clean validation reconstruction error. Patch novelty is normalized reconstruction error, $\lVert \hat{x}-x\rVert^2/\lVert x\rVert^2$, averaged over the image. Decoder reconstruction uses the same architecture on generated-token hidden states from clean training responses, with scores averaged over each response.

\paragraph{Nearest-neighbor and Mahalanobis.}
At ViT layer $\ell$, let $h_{\ell,p}(x)$ be the representation of patch $p$ from image $x$. We obtain an image-level representation by mean-pooling the patches, $\bar h_\ell(x)=P_\ell(x)^{-1}\sum_{p=1}^{P_\ell(x)}h_{\ell,p}(x)$. We estimate a separate clean mean $\mu_\ell$ and covariance $\Sigma_\ell$ from the pooled training embeddings at each layer. The image-level Mahalanobis score is
\[
 s_\ell(x)=(\bar h_\ell(x)-\mu_\ell)^\top(\Sigma_\ell+\lambda_\ell I)^{-1}(\bar h_\ell(x)-\mu_\ell),
\qquad \lambda_\ell=10^{-3}\,\overline{\operatorname{diag}(\Sigma_\ell)}.
\]
Each ViT block and the patch merger has its own fitted detector. We compare scores across layers without sharing a covariance matrix across different representation spaces.

We fit patch-level Mahalanobis and $k$-NN estimators independently at each representation location. Patch-level reference sets contain 32 clean training patches per figure, and evaluation scores are averaged over 256 sampled patches per image. $k$-NN uses L2-normalized features and cosine distance to the $k$-th nearest clean neighbor ($k=10$). Image-level distance variants use mean-pooled embeddings from the training and evaluation figures. We select the variant on development data.

\paragraph{Per-condition results.}
Table~\ref{tab:rungs} reports accuracy, error counts, novelty AUROC, softmax correctness AUROC, and token-level onset results for every condition.

\begin{table}[H]
    \caption{Per-condition results on the test ladder ($n=300$ per rung). EM: exact match. Nov.: novelty AUROC against the clean reference. SM corr.: length-adjusted softmax correctness AUROC (n/a where a rung has fewer than 5 errors or 5 correct outputs). Onset: content-token onset-vs-correct AUROC / AP. The $n$ wrong column counts incorrect responses; $n$ onset counts localizable error onsets, with zero or more per incorrect response and none for omissions.}
    \label{tab:rungs}
    \centering
    \scriptsize
    \resizebox{\linewidth}{!}{\begin{tabular}{lrrrrrrrr}
\toprule
Rung & EM & $n$ wrong & AE nov. & Maha.\ nov. & SM nov. & SM corr. & $n$ onset & onset AUROC / AP \\
\midrule
L0\_base & 1.000 & 0 & n/a & n/a & n/a & n/a & 0 & n/a \\
S1\_substyles & 0.543 & 137 & 1.000 & 1.000 & 0.794 & 0.950 & 77 & 0.984 / 0.154 \\
S2\_engines & 0.950 & 15 & 1.000 & 1.000 & 0.697 & 0.931 & 14 & 0.983 / 0.313 \\
S3\_page\_look & 0.997 & 1 & 0.979 & 0.992 & 0.491 & n/a & 0 & n/a \\
S4\_blur\_weak & 1.000 & 0 & 1.000 & 1.000 & 0.567 & n/a & 0 & n/a \\
S4\_blur\_strong & 0.077 & 277 & 1.000 & 1.000 & 1.000 & 0.943 & 269 & 0.917 / 0.199 \\
S4\_noise\_weak & 1.000 & 0 & 1.000 & 1.000 & 0.482 & n/a & 0 & n/a \\
S4\_noise\_strong & 0.993 & 2 & 1.000 & 1.000 & 0.553 & n/a & 1 & 1.000 / 0.333 \\
S4\_lowres\_weak & 1.000 & 0 & 1.000 & 1.000 & 0.519 & n/a & 0 & n/a \\
S4\_lowres\_strong & 0.860 & 42 & 1.000 & 1.000 & 0.842 & 0.889 & 41 & 0.989 / 0.317 \\
S4\_jpeg\_weak & 0.993 & 2 & 0.999 & 1.000 & 0.478 & n/a & 2 & 0.988 / 0.503 \\
S4\_jpeg\_strong & 0.990 & 3 & 1.000 & 1.000 & 0.559 & n/a & 4 & 0.991 / 0.142 \\
S4\_contrast\_weak & 1.000 & 0 & 1.000 & 1.000 & 0.504 & n/a & 0 & n/a \\
S4\_contrast\_strong & 1.000 & 0 & 1.000 & 1.000 & 0.515 & n/a & 0 & n/a \\
S4\_skew\_weak & 0.997 & 1 & 1.000 & 1.000 & 0.546 & n/a & 1 & 1.000 / 1.000 \\
S4\_skew\_strong & 0.670 & 99 & 1.000 & 1.000 & 0.788 & 0.725 & 65 & 0.791 / 0.150 \\
T1\_dense & 0.917 & 25 & 0.997 & 0.983 & 0.960 & 0.917 & 23 & 0.997 / 0.297 \\
T2\_arrow\_semantics & 0.380 & 186 & 0.649 & 0.858 & 0.744 & 0.906 & 63 & 0.922 / 0.163 \\
T3\_long & 0.637 & 109 & 1.000 & 1.000 & 0.992 & 0.951 & 102 & 0.991 / 0.371 \\
C1\_text & 0.200 & 240 & 0.954 & 0.985 & 0.968 & 0.699 & 276 & 0.757 / 0.090 \\
C2\_nested & 0.297 & 211 & 0.754 & 0.826 & 0.823 & 0.994 & 154 & 0.942 / 0.300 \\
C3\_database & 0.000 & 300 & 0.994 & 1.000 & 0.972 & n/a & 173 & 0.915 / 0.381 \\
C4\_decoration & 0.653 & 104 & 0.968 & 0.982 & 0.893 & 0.927 & 24 & 0.978 / 0.034 \\
kitchen\_sink & 0.137 & 259 & 1.000 & 1.000 & 0.980 & 0.875 & 250 & 0.832 / 0.070 \\
\bottomrule
\end{tabular}}
\end{table}

\section{Representation-depth ablation}
\label{app:depth}
Each estimator is fitted independently on clean training activations at each representation location. Table~\ref{tab:depth} reports novelty AUROC for representative ViT layers and the patch merger, including image and patch-level Mahalanobis scores. Encoder autoencoder correctness AUROC does not exceed $0.677$ at these locations. Table~\ref{tab:decdepth} reports the decoder scores.

\begin{table}[H]
    \caption{Novelty AUROC (23 shifted rungs) and autoencoder correctness AUROC (within-condition, length-adjusted for softmax) across the vision-to-text pathway.}
    \label{tab:depth}
    \centering
    \small
    \resizebox{\linewidth}{!}{\begin{tabular}{lrrrrr}
\toprule
Tap & AE nov. & $k$-NN nov. & Maha.\ (image) nov. & Maha.\ (patch) nov. & AE corr. \\
\midrule
ViT block 0 & 0.841 & 0.725 & 0.878 & 0.733 & 0.526 \\
ViT block 4 & 0.899 & 0.894 & 0.949 & 0.888 & 0.592 \\
ViT block 8 & 0.956 & 0.954 & 0.972 & 0.941 & 0.643 \\
ViT block 11 & 0.969 & 0.962 & 0.980 & 0.961 & 0.652 \\
ViT block 12 & 0.968 & 0.954 & 0.979 & 0.959 & 0.664 \\
ViT block 16 & 0.972 & 0.962 & 0.984 & 0.974 & 0.661 \\
ViT block 17 & 0.972 & 0.963 & 0.984 & 0.974 & 0.663 \\
ViT block 20 & 0.966 & 0.958 & 0.982 & 0.963 & 0.670 \\
ViT block 22 & 0.957 & 0.952 & 0.981 & 0.959 & 0.670 \\
ViT block 24 & 0.949 & 0.946 & 0.980 & 0.955 & 0.662 \\
ViT block 25 & 0.942 & 0.929 & 0.979 & 0.949 & 0.658 \\
ViT block 26 & 0.627 & 0.753 & 0.943 & 0.786 & 0.507 \\
Patch merger & 0.918 & 0.953 & 0.966 & 0.911 & 0.677 \\
\midrule
Decoder softmax & \multicolumn{4}{c}{0.719} & 0.892 \\
\bottomrule
\end{tabular}}
\end{table}

\begin{table}[H]
    \caption{Decoder-side reconstruction and hidden-state probe at the attention-block input of selected layers (within-condition correctness, novelty against the clean reference).}
    \label{tab:decdepth}
    \centering
    \small
    \begin{tabular}{lrrrr}
\toprule
Decoder layer & AE nov. & AE corr. & Probe nov. & Probe corr. \\
\midrule
L0 attn & 0.577 & 0.640 & 0.612 & 0.665 \\
L4 attn & 0.657 & 0.686 & 0.461 & 0.757 \\
L8 attn & 0.686 & 0.722 & 0.491 & 0.771 \\
L12 attn & 0.709 & 0.729 & 0.549 & 0.792 \\
L16 attn & 0.760 & 0.763 & 0.594 & 0.839 \\
L18 attn & 0.779 & 0.781 & 0.630 & 0.852 \\
L20 attn & 0.786 & 0.797 & 0.603 & 0.858 \\
L24 attn & 0.771 & 0.805 & 0.607 & 0.863 \\
L28 attn & 0.758 & 0.798 & 0.613 & 0.858 \\
L31 attn & 0.736 & 0.781 & 0.611 & 0.865 \\
\bottomrule
\end{tabular}
\end{table}

\section{Onset detection under shift}
\label{app:onset-shift}
Table~\ref{tab:rungs} gives content-token onset AUROC, average precision, and onset counts for each condition. Conditions with fewer than 10 onsets contain too few positive tokens for reliable individual comparisons. Among conditions with more onsets, softmax performs worst for multi-line text (C1, $0.757$), strong skew ($0.791$), and the combined shift ($0.832$), and best for long call flows (T3, $0.991$) and dense graphs (T1, $0.997$).

\newpage
\input{checklist.tex}
\end{document}

%% file: checklist.tex
\section*{NeurIPS Paper Checklist}
\begin{enumerate}

\item {\bf Claims}
    \item[] Question: Do the main claims made in the abstract and introduction accurately reflect the paper's contributions and scope?
    \item[] Answer: \answerYes{}
    \item[] Justification: The abstract and Introduction state the paper's central distinction between input novelty and prediction correctness, the proposed placement hypotheses, and the constrained task-specific VLM setting in which they are evaluated. The empirical scope and limitations of these claims are further discussed in Section~\ref{sec:discussion}.
    \item[] Guidelines:
    \begin{itemize}
        \item The answer \answerNA{} means that the abstract and introduction do not include the claims made in the paper.
        \item The abstract and/or introduction should clearly state the claims made, including the contributions made in the paper and important assumptions and limitations. A \answerNo{} or \answerNA{} answer to this question will not be perceived well by the reviewers. 
        \item The claims made should match theoretical and experimental results, and reflect how much the results can be expected to generalize to other settings. 
        \item It is fine to include aspirational goals as motivation as long as it is clear that these goals are not attained by the paper. 
    \end{itemize}

\item {\bf Limitations}
    \item[] Question: Does the paper discuss the limitations of the work performed by the authors?
    \item[] Answer: \answerYes{}
\item[] Justification: Section~\ref{sec:discussion} discusses the evaluation of one finetuned VLM on one synthetic extraction task, the combined visual and semantic effects of the shifts, exact-match scoring, and the observational nature of the representation-depth analysis.
    \item[] Guidelines:
    \begin{itemize}
        \item The answer \answerNA{} means that the paper has no limitation while the answer \answerNo{} means that the paper has limitations, but those are not discussed in the paper. 
        \item The authors are encouraged to create a separate ``Limitations'' section in their paper.
        \item The paper should point out any strong assumptions and how robust the results are to violations of these assumptions (e.g., independence assumptions, noiseless settings, model well-specification, asymptotic approximations only holding locally). The authors should reflect on how these assumptions might be violated in practice and what the implications would be.
        \item The authors should reflect on the scope of the claims made, e.g., if the approach was only tested on a few datasets or with a few runs. In general, empirical results often depend on implicit assumptions, which should be articulated.
        \item The authors should reflect on the factors that influence the performance of the approach. For example, a facial recognition algorithm may perform poorly when image resolution is low or images are taken in low lighting. Or a speech-to-text system might not be used reliably to provide closed captions for online lectures because it fails to handle technical jargon.
        \item The authors should discuss the computational efficiency of the proposed algorithms and how they scale with dataset size.
        \item If applicable, the authors should discuss possible limitations of their approach to address problems of privacy and fairness.
        \item While the authors might fear that complete honesty about limitations might be used by reviewers as grounds for rejection, a worse outcome might be that reviewers discover limitations that aren't acknowledged in the paper. The authors should use their best judgment and recognize that individual actions in favor of transparency play an important role in developing norms that preserve the integrity of the community. Reviewers will be specifically instructed to not penalize honesty concerning limitations.
    \end{itemize}

\item {\bf Theory assumptions and proofs}
    \item[] Question: For each theoretical result, does the paper provide the full set of assumptions and a complete (and correct) proof?
    \item[] Answer: \answerNA{}
\item[] Justification: The paper does not present theoretical results, theorems, or formal proofs.
    \item[] Guidelines:
    \begin{itemize}
        \item The answer \answerNA{} means that the paper does not include theoretical results. 
        \item All the theorems, formulas, and proofs in the paper should be numbered and cross-referenced.
        \item All assumptions should be clearly stated or referenced in the statement of any theorems.
        \item The proofs can either appear in the main paper or the supplemental material, but if they appear in the supplemental material, the authors are encouraged to provide a short proof sketch to provide intuition. 
        \item Inversely, any informal proof provided in the core of the paper should be complemented by formal proofs provided in appendix or supplemental material.
        \item Theorems and Lemmas that the proof relies upon should be properly referenced. 
    \end{itemize}

    \item {\bf Experimental result reproducibility}
    \item[] Question: Does the paper fully disclose all the information needed to reproduce the main experimental results of the paper to the extent that it affects the main claims and/or conclusions of the paper (regardless of whether the code and data are provided or not)?
    \item[] Answer: \answerYes{}
\item[] Justification: The paper specifies the model and finetuning setup, synthetic data-generation and distribution-shift procedures, estimator architectures and training, and evaluation protocol in Sections~\ref{sec:task}--4 and the appendix.
    \item[] Guidelines:
    \begin{itemize}
        \item The answer \answerNA{} means that the paper does not include experiments.
        \item If the paper includes experiments, a \answerNo{} answer to this question will not be perceived well by the reviewers: Making the paper reproducible is important, regardless of whether the code and data are provided or not.
        \item If the contribution is a dataset and\slash or model, the authors should describe the steps taken to make their results reproducible or verifiable. 
        \item Depending on the contribution, reproducibility can be accomplished in various ways. For example, if the contribution is a novel architecture, describing the architecture fully might suffice, or if the contribution is a specific model and empirical evaluation, it may be necessary to either make it possible for others to replicate the model with the same dataset, or provide access to the model. In general. releasing code and data is often one good way to accomplish this, but reproducibility can also be provided via detailed instructions for how to replicate the results, access to a hosted model (e.g., in the case of a large language model), releasing of a model checkpoint, or other means that are appropriate to the research performed.
        \item While NeurIPS does not require releasing code, the conference does require all submissions to provide some reasonable avenue for reproducibility, which may depend on the nature of the contribution. For example
        \begin{enumerate}
            \item If the contribution is primarily a new algorithm, the paper should make it clear how to reproduce that algorithm.
            \item If the contribution is primarily a new model architecture, the paper should describe the architecture clearly and fully.
            \item If the contribution is a new model (e.g., a large language model), then there should either be a way to access this model for reproducing the results or a way to reproduce the model (e.g., with an open-source dataset or instructions for how to construct the dataset).
            \item We recognize that reproducibility may be tricky in some cases, in which case authors are welcome to describe the particular way they provide for reproducibility. In the case of closed-source models, it may be that access to the model is limited in some way (e.g., to registered users), but it should be possible for other researchers to have some path to reproducing or verifying the results.
        \end{enumerate}
    \end{itemize}

\item {\bf Open access to data and code}
    \item[] Question: Does the paper provide open access to the data and code, with sufficient instructions to faithfully reproduce the main experimental results, as described in supplemental material?
    \item[] Answer: \answerNo{}
\item[] Justification: The code and data used for the experiments are proprietary and cannot be publicly released. The manuscript provides the methodological and experimental details needed to understand and reproduce the approach where possible.
    \item[] Guidelines:
    \begin{itemize}
        \item The answer \answerNA{} means that paper does not include experiments requiring code.
        \item Please see the NeurIPS code and data submission guidelines (\url{https://neurips.cc/public/guides/CodeSubmissionPolicy}) for more details.
        \item While we encourage the release of code and data, we understand that this might not be possible, so \answerNo{} is an acceptable answer. Papers cannot be rejected simply for not including code, unless this is central to the contribution (e.g., for a new open-source benchmark).
        \item The instructions should contain the exact command and environment needed to run to reproduce the results. See the NeurIPS code and data submission guidelines (\url{https://neurips.cc/public/guides/CodeSubmissionPolicy}) for more details.
        \item The authors should provide instructions on data access and preparation, including how to access the raw data, preprocessed data, intermediate data, and generated data, etc.
        \item The authors should provide scripts to reproduce all experimental results for the new proposed method and baselines. If only a subset of experiments are reproducible, they should state which ones are omitted from the script and why.
        \item At submission time, to preserve anonymity, the authors should release anonymized versions (if applicable).
        \item Providing as much information as possible in supplemental material (appended to the paper) is recommended, but including URLs to data and code is permitted.
    \end{itemize}

\item {\bf Experimental setting/details}
    \item[] Question: Does the paper specify all the training and test details (e.g., data splits, hyperparameters, how they were chosen, type of optimizer) necessary to understand the results?
    \item[] Answer: \answerYes{}
\item[] Justification: The paper specifies the training and validation splits, finetuning configuration and hyperparameters, generation settings, distribution-shift evaluation suite, estimator training procedures, and evaluation metrics in Section~\ref{sec:task} and the appendix.
    \item[] Guidelines:
    \begin{itemize}
        \item The answer \answerNA{} means that the paper does not include experiments.
        \item The experimental setting should be presented in the core of the paper to a level of detail that is necessary to appreciate the results and make sense of them.
        \item The full details can be provided either with the code, in appendix, or as supplemental material.
    \end{itemize}

\item {\bf Experiment statistical significance}
    \item[] Question: Does the paper report error bars suitably and correctly defined or other appropriate information about the statistical significance of the experiments?
    \item[] Answer: \answerYes{}
\item[] Justification: The paper reports 95\% bootstrap confidence intervals for key uncertainty-estimation results. Appendix~\ref{app:evaluation} specifies 1{,}000 unpaired bootstrap resamples over responses; diagrams are independently generated across conditions, with no pairing by base-diagram identity. These intervals capture response-sampling variability, not variation across training runs.
    \item[] Guidelines:
    \begin{itemize}
        \item The answer \answerNA{} means that the paper does not include experiments.
        \item The authors should answer \answerYes{} if the results are accompanied by error bars, confidence intervals, or statistical significance tests, at least for the experiments that support the main claims of the paper.
        \item The factors of variability that the error bars are capturing should be clearly stated (for example, train/test split, initialization, random drawing of some parameter, or overall run with given experimental conditions).
        \item The method for calculating the error bars should be explained (closed form formula, call to a library function, bootstrap, etc.)
        \item The assumptions made should be given (e.g., Normally distributed errors).
        \item It should be clear whether the error bar is the standard deviation or the standard error of the mean.
        \item It is OK to report 1-sigma error bars, but one should state it. The authors should preferably report a 2-sigma error bar than state that they have a 96\% CI, if the hypothesis of Normality of errors is not verified.
        \item For asymmetric distributions, the authors should be careful not to show in tables or figures symmetric error bars that would yield results that are out of range (e.g., negative error rates).
        \item If error bars are reported in tables or plots, the authors should explain in the text how they were calculated and reference the corresponding figures or tables in the text.
    \end{itemize}

\item {\bf Experiments compute resources}
    \item[] Question: For each experiment, does the paper provide sufficient information on the computer resources (type of compute workers, memory, time of execution) needed to reproduce the experiments?
    \item[] Answer: \answerYes{}
\item[] Justification: Appendix~\ref{app:compute} reports the GPU hardware, memory, approximate runtime of the primary experiments, and estimated total compute used for the project.
    \item[] Guidelines:
    \begin{itemize}
        \item The answer \answerNA{} means that the paper does not include experiments.
        \item The paper should indicate the type of compute workers CPU or GPU, internal cluster, or cloud provider, including relevant memory and storage.
        \item The paper should provide the amount of compute required for each of the individual experimental runs as well as estimate the total compute. 
        \item The paper should disclose whether the full research project required more compute than the experiments reported in the paper (e.g., preliminary or failed experiments that didn't make it into the paper). 
    \end{itemize}
    
\item {\bf Code of ethics}
    \item[] Question: Does the research conducted in the paper conform, in every respect, with the NeurIPS Code of Ethics \url{https://neurips.cc/public/EthicsGuidelines}?
    \item[] Answer: \answerYes{}
\item[] Justification: The research uses synthetic task data and does not involve human subjects, sensitive personal data, or high-risk model release. We have reviewed the NeurIPS Code of Ethics and are not aware of any aspect of the work that conflicts with it.
    \item[] Guidelines:
    \begin{itemize}
        \item The answer \answerNA{} means that the authors have not reviewed the NeurIPS Code of Ethics.
        \item If the authors answer \answerNo, they should explain the special circumstances that require a deviation from the Code of Ethics.
        \item The authors should make sure to preserve anonymity (e.g., if there is a special consideration due to laws or regulations in their jurisdiction).
    \end{itemize}

\item {\bf Broader impacts}
    \item[] Question: Does the paper discuss both potential positive societal impacts and negative societal impacts of the work performed?
    \item[] Answer: \answerYes{}
\item[] Justification: Section~\ref{sec:discussion} discusses potential benefits for distribution monitoring, data acquisition, abstention, and review, as well as the risk of misplaced confidence when these signals are applied outside the evaluated setting.
    \item[] Guidelines:
    \begin{itemize}
        \item The answer \answerNA{} means that there is no societal impact of the work performed.
        \item If the authors answer \answerNA{} or \answerNo, they should explain why their work has no societal impact or why the paper does not address societal impact.
        \item Examples of negative societal impacts include potential malicious or unintended uses (e.g., disinformation, generating fake profiles, surveillance), fairness considerations (e.g., deployment of technologies that could make decisions that unfairly impact specific groups), privacy considerations, and security considerations.
        \item The conference expects that many papers will be foundational research and not tied to particular applications, let alone deployments. However, if there is a direct path to any negative applications, the authors should point it out. For example, it is legitimate to point out that an improvement in the quality of generative models could be used to generate Deepfakes for disinformation. On the other hand, it is not needed to point out that a generic algorithm for optimizing neural networks could enable people to train models that generate Deepfakes faster.
        \item The authors should consider possible harms that could arise when the technology is being used as intended and functioning correctly, harms that could arise when the technology is being used as intended but gives incorrect results, and harms following from (intentional or unintentional) misuse of the technology.
        \item If there are negative societal impacts, the authors could also discuss possible mitigation strategies (e.g., gated release of models, providing defenses in addition to attacks, mechanisms for monitoring misuse, mechanisms to monitor how a system learns from feedback over time, improving the efficiency and accessibility of ML).
    \end{itemize}
    
\item {\bf Safeguards}
    \item[] Question: Does the paper describe safeguards that have been put in place for responsible release of data or models that have a high risk for misuse (e.g., pre-trained language models, image generators, or scraped datasets)?
    \item[] Answer: \answerNA{}
\item[] Justification: The work does not release a high-risk model, scraped dataset, or other asset requiring special safeguards for public distribution.
    \item[] Guidelines:
    \begin{itemize}
        \item The answer \answerNA{} means that the paper poses no such risks.
        \item Released models that have a high risk for misuse or dual-use should be released with necessary safeguards to allow for controlled use of the model, for example by requiring that users adhere to usage guidelines or restrictions to access the model or implementing safety filters. 
        \item Datasets that have been scraped from the Internet could pose safety risks. The authors should describe how they avoided releasing unsafe images.
        \item We recognize that providing effective safeguards is challenging, and many papers do not require this, but we encourage authors to take this into account and make a best faith effort.
    \end{itemize}

\item {\bf Licenses for existing assets}
    \item[] Question: Are the creators or original owners of assets (e.g., code, data, models), used in the paper, properly credited and are the license and terms of use explicitly mentioned and properly respected?
    \item[] Answer: \answerYes{}
\item[] Justification: Existing model assets are appropriately credited where applicable and were used in accordance with their respective licenses and terms of use. Foundation models used for synthetic data generation were accessed under applicable enterprise terms.
    \item[] Guidelines:
    \begin{itemize}
        \item The answer \answerNA{} means that the paper does not use existing assets.
        \item The authors should cite the original paper that produced the code package or dataset.
        \item The authors should state which version of the asset is used and, if possible, include a URL.
        \item The name of the license (e.g., CC-BY 4.0) should be included for each asset.
        \item For scraped data from a particular source (e.g., website), the copyright and terms of service of that source should be provided.
        \item If assets are released, the license, copyright information, and terms of use in the package should be provided. For popular datasets, \url{paperswithcode.com/datasets} has curated licenses for some datasets. Their licensing guide can help determine the license of a dataset.
        \item For existing datasets that are re-packaged, both the original license and the license of the derived asset (if it has changed) should be provided.
        \item If this information is not available online, the authors are encouraged to reach out to the asset's creators.
    \end{itemize}

\item {\bf New assets}
    \item[] Question: Are new assets introduced in the paper well documented and is the documentation provided alongside the assets?
    \item[] Answer: \answerNA{}
\item[] Justification: The paper does not release any new dataset, model, or code asset.
    \item[] Guidelines:
    \begin{itemize}
        \item The answer \answerNA{} means that the paper does not release new assets.
        \item Researchers should communicate the details of the dataset\slash code\slash model as part of their submissions via structured templates. This includes details about training, license, limitations, etc. 
        \item The paper should discuss whether and how consent was obtained from people whose asset is used.
        \item At submission time, remember to anonymize your assets (if applicable). You can either create an anonymized URL or include an anonymized zip file.
    \end{itemize}

\item {\bf Crowdsourcing and research with human subjects}
    \item[] Question: For crowdsourcing experiments and research with human subjects, does the paper include the full text of instructions given to participants and screenshots, if applicable, as well as details about compensation (if any)? 
    \item[] Answer: \answerNA{}
\item[] Justification: The research does not involve crowdsourcing or human subjects.
    \item[] Guidelines:
    \begin{itemize}
        \item The answer \answerNA{} means that the paper does not involve crowdsourcing nor research with human subjects.
        \item Including this information in the supplemental material is fine, but if the main contribution of the paper involves human subjects, then as much detail as possible should be included in the main paper. 
        \item According to the NeurIPS Code of Ethics, workers involved in data collection, curation, or other labor should be paid at least the minimum wage in the country of the data collector. 
    \end{itemize}

\item {\bf Institutional review board (IRB) approvals or equivalent for research with human subjects}
    \item[] Question: Does the paper describe potential risks incurred by study participants, whether such risks were disclosed to the subjects, and whether Institutional Review Board (IRB) approvals (or an equivalent approval/review based on the requirements of your country or institution) were obtained?
    \item[] Answer: \answerNA{}
\item[] Justification: The research does not involve human subjects or crowdsourcing and therefore does not require IRB approval or equivalent human-subjects review.
    \item[] Guidelines:
    \begin{itemize}
        \item The answer \answerNA{} means that the paper does not involve crowdsourcing nor research with human subjects.
        \item Depending on the country in which research is conducted, IRB approval (or equivalent) may be required for any human subjects research. If you obtained IRB approval, you should clearly state this in the paper. 
        \item We recognize that the procedures for this may vary significantly between institutions and locations, and we expect authors to adhere to the NeurIPS Code of Ethics and the guidelines for their institution. 
        \item For initial submissions, do not include any information that would break anonymity (if applicable), such as the institution conducting the review.
    \end{itemize}

\item {\bf Declaration of LLM usage}
    \item[] Question: Does the paper describe the usage of LLMs if it is an important, original, or non-standard component of the core methods in this research? Note that if the LLM is used only for writing, editing, or formatting purposes and does \emph{not} impact the core methodology, scientific rigor, or originality of the research, declaration is not required.
    \item[] Answer: \answerYes{}
\item[] Justification: Foundation models are used as part of the synthetic data-generation pipeline, as described in Section~\ref{sec:task}. They are not used to label model outputs or evaluate experimental results.
    \item[] Guidelines:
    \begin{itemize}
        \item The answer \answerNA{} means that the core method development in this research does not involve LLMs as any important, original, or non-standard components.
        \item Please refer to our LLM policy in the NeurIPS handbook for what should or should not be described.
    \end{itemize}

\end{enumerate}